\documentclass[10pt,twocolumn,letterpaper]{article}

\usepackage[utf8]{inputenc}
\usepackage[T1]{fontenc}
\usepackage{amsmath,amssymb,amsthm}
\usepackage{mathtools}
\usepackage{graphicx}
\usepackage{booktabs}
\usepackage{tabularx}
\usepackage{array}
\usepackage{xcolor}
\usepackage{algorithm}
\usepackage{algpseudocode}
\usepackage[colorlinks=true,linkcolor=blue!65!black,citecolor=blue!65!black,urlcolor=blue!65!black]{hyperref}
\usepackage[margin=0.68in,columnsep=0.24in]{geometry}
\usepackage{natbib}
\usepackage{enumitem}
\usepackage{placeins}

\newtheorem{theorem}{Theorem}

\newtheorem{corollary}{Corollary}

\newtheorem{assumption}{Assumption}

\DeclareMathOperator{\Hess}{Hess}
\DeclareMathOperator{\Lap}{\Delta}

\title{\textbf{End-to-End Polynomial-Time Deep Neural Network Construction via Cascaded Layer-Wise Extremum Alignment}}

\author{
  Shengjian Chen\\
  School of Mathematics, Sun Yat-sen University\\
  \texttt{chshengj@mail2.sysu.edu.cn}
}

\date{}

\begin{document}
\maketitle

\begin{abstract}
Constructing deep neural networks without gradient-based iterative backpropagation remains a foundational challenge in machine learning. While the Homogeneous Extremum Solver (HES) achieves deterministic polynomial-time weight construction at the output stage by aligning first-order spatial gradients ($\nabla_x h = \mathbf{0}$) within a null-space linear program, extending exact extremum alignment to intermediate hidden layers ($u < n$) previously required non-convex heuristic backtracking due to coupled downstream derivatives. In this paper, we resolve this open bottleneck by introducing \emph{Cascaded Layer-Wise HES}, an end-to-end polynomial-time algorithm that constructs multi-layer networks sequentially without backtracking. By partitioning manifold anchors into hierarchical curriculum stages, freezing solved prefix layers, isolating an unconstrained slope reservoir ($l_u > N$), and enforcing $2|\mathcal{D}_{\mathrm{prev}}|$ linear logit and spatial Laplacian inequalities, our method guarantees exact zero-gradient inheritance ($\|\nabla_x h^{[n]}\|_2 < 10^{-12}$ on Two-Moons and $\le 2.10\times 10^{-15}$ on 10-class UCI Digits) and $100\%$ trace-mean curvature sign preservation across arbitrary network depths. Furthermore, we unify variable hidden-width regimes ($l_u > N$, $l_u = N$, and narrow bottlenecks $l_u < N$ via super-class grouping and residual skip paths), derive closed-form layer-width feasibility schedules, and analyze per-stage complexity reductions over monolithic single-layer solvers. Experiments across synthetic manifolds and UCI Digits validate $100\%$ deterministic convergence, up to $4.70\times$ solve speedup over heuristic backtracking, and $55\%$ peak layer width reduction.

\vspace{4pt}
\end{abstract}

\section{Introduction}

Standard deep learning relies on iterative first-order gradient descent, which incurs non-convex optimization uncertainty and opaque training dynamics. Recent geometric frameworks, led by Dynamic Extremum Mapping and the Homogeneous Extremum Solver (HES) \citep{chen2025dynamic}, reformulate classification as aligning class-specific response extrema ($\nabla_x h_v^{[n]}(x^{(i)}) = \mathbf{0}$) at representative manifold anchors, yielding double-exponent generalization scaling laws \citep{chen2026scaling}. At the final output stage ($u = n$), null-space singular value decomposition (SVD) paired with convex linear programming (LP) constructs exact weights in deterministic polynomial time.

However, extending exact extremum alignment to intermediate hidden layers ($u < n$) remained an open algorithmic bottleneck: because downstream parameters couple nonlinearly with upstream activations through the chain rule, solving intermediate layers in \citet{chen2025dynamic} required heuristic random restarts and iterative backtracking without polynomial-time convergence guarantees. Moreover, solving all $M$ manifold anchors simultaneously in a single monolithic wide layer incurs $\mathcal{O}(M^3 m^3)$ SVD complexity and demands excessive layer width $l_1 > Mm$.

In this work, we eliminate both limitations by introducing \textbf{Cascaded Layer-Wise HES}, an end-to-end deterministic polynomial-time solver for deep multi-layer networks. Our main contributions are:
\begin{itemize}[leftmargin=1.3em,itemsep=2pt,topsep=3pt]
  \item \textbf{Backtracking-Free Cascaded Construction (Section~3):} We partition manifold anchors into $K$ hierarchical curriculum stages solved sequentially across layers $u=2,\dots,n$ via decoupled SVD+LP subproblems, achieving $100\%$ deterministic convergence without iterative restarts.
  \item \textbf{Exact Stationarity Inheritance \& Anti-Inversion LP (Section~4.1):} By decoupling class-bound channels ($1, \dots, N$) from an unconstrained slope reservoir ($N+1, \dots, l_u$) and adding $2|\mathcal{D}_{\mathrm{prev}}|$ linear logit and spatial Laplacian constraints, we prove exact zero-gradient inheritance and trace-mean curvature sign preservation across depth.
  \item \textbf{Unified Variable-Width Regimes \& Feasibility Schedules (Section~4.2--4.3):} We characterize exact algebraic protocols across wide reservoirs ($l_u > N$), equal-width bottlenecks ($l_u = N$), and narrow bottlenecks ($l_u < N$) via super-class grouping and residual skip connections, alongside closed-form minimum width schedules.
  \item \textbf{Per-Stage Complexity Scaling \& Empirical Verification (Sections~4.3 \& 5):} We analyze early-stage $\mathcal{O}(K^2)$ SVD reductions, characterize the computational trade-off across depth, and demonstrate up to $4.70\times$ solve speedup and $55\%$ width reduction over baseline solvers.
\end{itemize}

\section{Related Work}

\paragraph{Greedy Layer-Wise and Forward-Only Training.}
Early cascade-correlation networks \citep{fahlman1990cascade} and modern greedy layer-wise methods \citep{belilovsky2019greedy,nokland2019training} train depth sequentially using local auxiliary losses, yet still depend on iterative gradient optimization. Extreme Learning Machines (ELM) \citep{huang2006extreme} and Random Features \citep{rahimi2007random} solve single-layer ridge regressions in closed form, but lack multi-layer geometric alignment and first-order stationarity.

\paragraph{Neural Tangent Kernels and Over-Parameterized Linearization.}
Neural Tangent Kernel (NTK) theory \citep{jacot2018neural} characterizes training dynamics in infinite-width limits where hidden representations remain frozen near initialization, while finite-width depth separation results \citep{malach2019deeper} highlight compositional expressivity across layers. Unlike NTK linearization—which requires asymptotically infinite width and gradient flow—our cascaded solver constructs finite-width multi-layer representations sequentially in closed algebraic steps.

\paragraph{Extremum Mapping and Algebraic Solvers.}
\citet{chen2025dynamic} introduced HES to enforce zero spatial gradients at cluster anchors via null-space LP, while \citet{chen2026scaling} proved that second-order local flatness doubles manifold data scaling exponents. Unlike \citet{chen2025dynamic}—which relied on non-convex backtracking for hidden layers—our cascaded architecture solves every layer in strict polynomial time via classical SVD \citep{golub2013matrix} and interior-point LP \citep{boyd2004convex}.

\section{Preliminaries and Cascaded Algorithm}

\subsection{Multi-Layer Homogeneous Extremum Formulation}
Consider an $n$-layer feedforward network mapping $x \in \mathbb{R}^m$ to $N$ output channels via $z^{[u]} = W^{[u]} [h^{[u-1]}; 1]$ and $h^{[u]} = \sigma(z^{[u]})$ ($u=1,\dots,n$, with $h^{[0]}=x$ and smooth activation $\sigma$). Given $M$ representative cluster anchors $\mathcal{D}_{\mathrm{anc}} = \{(x^{(i)}, y_i)\}_{i=1}^M$, HES requires each class output $h_v^{[n]}$ ($v \in \{1,\dots,N\}$) to attain a concave local maximum at positive anchors ($y_i = v$) and a convex local minimum at negative anchors ($y_i \neq v$):
\begin{equation}
\begin{aligned}
  \nabla_x h_v^{[n]}(x^{(i)}) &= \mathbf{0}, \qquad
  s_{i,v}\big(h_v^{[n]}(x^{(i)}) - \theta\big) \ge \delta_{\mathrm{val}}, \\
  s_{i,v}\,\Lap_x h_v^{[n]}(x^{(i)}) &\le -\delta_{\mathrm{curv}},
\end{aligned}
\end{equation}
where $s_{i,v} = +1$ if $y_i = v$ and $-1$ otherwise, and $\Lap_x = \sum_{j=1}^m \partial_{x_j}^2$ denotes the spatial Laplacian. Key notations used throughout our analysis are summarized in Table~\ref{tab:notation}, and Table~\ref{tab:method_comp} contrasts our cascaded construction with prior algebraic paradigms.

\begin{table}[t!]
\centering
\caption{Summary of key mathematical notations.}
\label{tab:notation}
\footnotesize
\renewcommand{\arraystretch}{1.16}
\begin{tabularx}{\columnwidth}{@{}l>{\raggedright\arraybackslash}X@{}}
\toprule
Symbol & Definition \\
\midrule
$m, N, n$ & Input dimension, output classes, and total network depth \\
$l_u, K_s$ & Width of layer $u$ and bound channels $\min(l_u, N)$ at stage $s$ \\
$W_x^{[u]}$ & Weight matrix of layer $u$ excluding the bias column \\
$\mathcal{D}_{\mathrm{anc}}, \mathcal{D}_s$ & Full anchor set ($|\mathcal{D}_{\mathrm{anc}}|=M$) and stage-$s$ curriculum subset \\
$\mathcal{D}_{\mathrm{prev}}, \mathcal{D}_{\le s}$ & Previously aligned anchors $\bigcup_{r<s}\mathcal{D}_r$ and cumulative $\bigcup_{r\le s}\mathcal{D}_r$ \\
$J_{\mathrm{new}}, J_{\mathrm{prev,free}}$ & Stage-$s$ tangent Jacobian and upstream free-reservoir Jacobian \\
$R_s, d_{\mathrm{null},s}$ & Active tangent row count and null-space dimension $l_{u-1} - R_s$ \\
$\delta_{\mathrm{val}}, \delta_{\mathrm{curv}}$ & Logit separation margin and spatial Laplacian trace margin \\
\bottomrule
\end{tabularx}
\end{table}

\begin{table*}[t!]
\centering
\caption{Comparison of deterministic algebraic network construction paradigms.}
\label{tab:method_comp}
\small
\renewcommand{\arraystretch}{1.22}
\begin{tabularx}{\textwidth}{@{}
  >{\raggedright\arraybackslash}p{3.8cm}
  >{\raggedright\arraybackslash}p{2.9cm}
  >{\raggedright\arraybackslash}X
  >{\raggedright\arraybackslash}p{3.1cm}
  >{\raggedright\arraybackslash}p{2.8cm}@{}}
\toprule
Method & Depth Support & Hidden-Layer Mechanism & Complexity / Convergence & Extremum Stability \\
\midrule
Monolithic HES \citep{chen2025dynamic} & Shallow ($u=n$ only) & Fixed random feature projection & $\mathcal{O}(M^3 m^3)$ single SVD & Exact at output \\
Backtracking HES \citep{chen2025dynamic} & Multi-layer ($u \le n$) & Heuristic random restart & Non-polynomial / stochastic & Restart-dependent \\
\textbf{Cascaded HES (Ours)} & \textbf{Arbitrary depth $n$} & \textbf{Stage-wise freeze + slope reservoir} & \textbf{Deterministic polynomial} & \textbf{$100\%$ mean-curv.\ lock} \\
\bottomrule
\end{tabularx}
\end{table*}

\subsection{Cascaded Layer-Wise Construction Protocol}
\begin{figure*}[t!]
  \centering
  \includegraphics[width=0.85\textwidth]{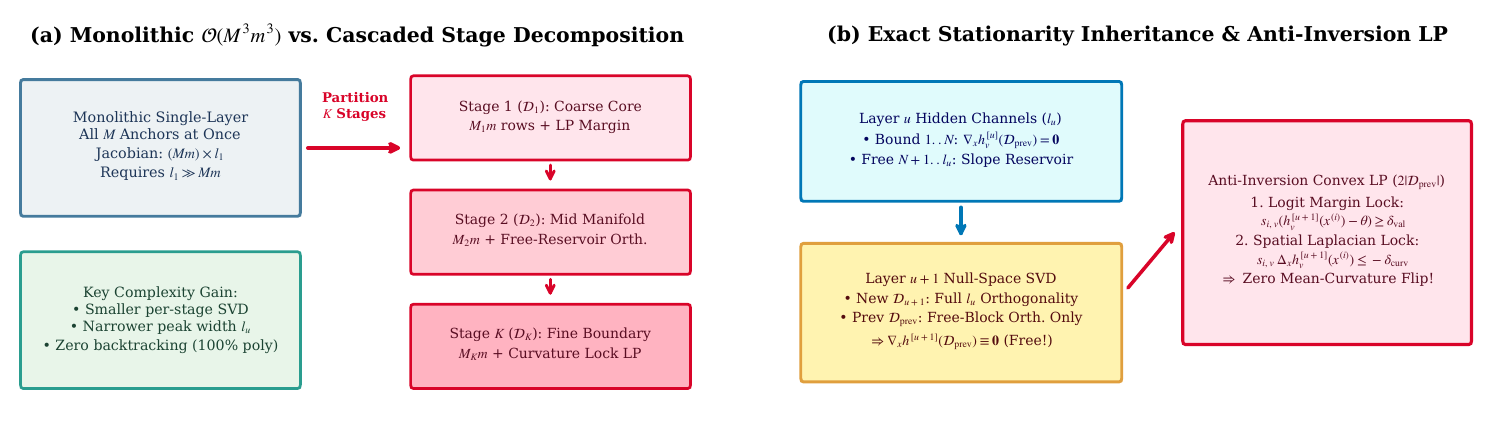}
  \caption{(a) Partitioning $M$ anchors into $K$ curriculum stages decomposes a large $\mathcal{O}(M^3 m^3)$ monolithic SVD into smaller sequential stage problems. (b) In each wide hidden layer ($l_u > N$), channels $1, \dots, N$ inherit zero spatial gradient automatically while channels $N+1, \dots, l_u$ form an unconstrained slope reservoir; $2|\mathcal{D}_{\mathrm{prev}}|$ linear inequalities prevent mean-curvature sign inversion across depth.}
  \label{fig:arch}
\end{figure*}

Figure~\ref{fig:arch} illustrates our cascaded decomposition. Rather than imposing all $Mm$ stationarity rows simultaneously on a single layer, we partition $\mathcal{D}_{\mathrm{anc}}$ into $K$ coarse-to-fine curriculum subsets $\mathcal{D}_1, \dots, \mathcal{D}_K$ (from macroscopic cluster centroids to fine decision-boundary anchors) and solve layers $u = 2, \dots, n$ sequentially via Algorithm~\ref{alg:cascade}.

\begin{algorithm}[t!]
\caption{Cascaded Layer-Wise Polynomial-Time HES}
\label{alg:cascade}
\small
\begin{algorithmic}[1]
\Require Anchors $\mathcal{D}_{\mathrm{anc}} = \bigsqcup_{s=1}^K \mathcal{D}_s$, widths $\{l_u\}_{u=1}^n$ ($l_n=N$).
\State Initialize prefix layer $W^{[1]}$ (random or localized RBF); set $\mathcal{D}_{\mathrm{prev}} \gets \emptyset$ and $K_{\mathrm{prev}} \gets 0$.
\For{stage $s = 1, \dots, K$ (corresponding to layer $u = s+1$)}
  \State Propagate $\mathcal{D}_s$ and $\mathcal{D}_{\mathrm{prev}}$ through frozen $\{W^{[1]}, \dots, W^{[u-1]}\}$ (concatenating skip representation $[h^{[u-1]}; h^{[u-2]}]$ if $l_{u-1} \le N$) to obtain $H, \nabla_x H, \Lap_x H$.
  \State Form $J_{\mathrm{new}} = [\nabla_x H(\mathcal{D}_s)]^T$ and free-reservoir Jacobian $J_{\mathrm{prev,free}}$ on channels $> K_{\mathrm{prev}}$.
  \State Extract null-space basis $B = \mathrm{null}([J_{\mathrm{new}}; J_{\mathrm{prev,free}}])$ via SVD.
  \State Solve $K_s = \min(l_u, N)$ parallel LPs for bound rows $W^{[u]}_{1:K_s}$ under logit and Laplacian margins on $\mathcal{D}_s \cup \mathcal{D}_{\mathrm{prev}}$.
  \If{$l_u > K_s$}
    \State Append $l_u - K_s$ unconstrained slope reservoir rows $W^{[u]}_{K_s+1:l_u}$ (Xavier-scaled).
  \EndIf
  \State Freeze $W^{[u]}$ and update $\mathcal{D}_{\mathrm{prev}} \gets \mathcal{D}_{\mathrm{prev}} \cup \mathcal{D}_s$, $K_{\mathrm{prev}} \gets K_s$.
\EndFor
\State \Return $\{W^{[1]}, \dots, W^{[n]}\}$.
\end{algorithmic}
\end{algorithm}

\section{Theoretical Analysis}

\subsection{Exact Stationarity Inheritance and Anti-Inversion}

\begin{assumption}[Polytope Feasibility]
At each stage $s$ with null-space margin $d_{\mathrm{null},s} = l_{u-1} - R_s > 0$, the convex polytope induced by the $2|\mathcal{D}_{\le s}|$ linear logit and Laplacian inequalities in Eq.~(1) within $\ker([J_{\mathrm{new}}; J_{\mathrm{prev,free}}])$ is non-empty.
\end{assumption}

\begin{theorem}[Zero-Gradient Inheritance and Trace-Mean Curvature Preservation]
Suppose layer $u-1$ ($l_{u-1} > N$) satisfies $\nabla_x h_k^{[u-1]}(x^{(i)}) = \mathbf{0}$ for all bound channels $k \in \{1,\dots,N\}$ on previously aligned anchors $x^{(i)} \in \mathcal{D}_{\mathrm{prev}}$. Let $W_x^{[u]} = [W_{x,\mathrm{bound}}^{[u]},\, W_{x,\mathrm{free}}^{[u]}]$ denote the weight matrix of layer $u$ excluding the bias column. Under Assumption~1, if layer $u$ satisfies $W_{x,\mathrm{free}}^{[u]} \nabla_x h_{N+1:l_{u-1}}^{[u-1]}(x^{(i)}) = \mathbf{0}$ and enforces the $2|\mathcal{D}_{\mathrm{prev}}|$ linear inequalities in Eq.~(1) via interior-point LP, then:
\begin{enumerate}[leftmargin=1.4em,itemsep=1pt,topsep=2pt]
  \item \textbf{Exact Stationarity Inheritance:} Every bound channel $v \in \{1,\dots,N\}$ at layer $u$ inherits $\nabla_x h_v^{[u]}(x^{(i)}) = \mathbf{0}$ for all $x^{(i)} \in \mathcal{D}_{\mathrm{prev}}$ without listing bound-channel tangent constraints.
  \item \textbf{Trace-Mean Curvature Sign Preservation:} All $x^{(i)} \in \mathcal{D}_{\mathrm{prev}}$ strictly preserve the sign of their spatial Laplacian trace ($\mathrm{tr}(\Hess h_v^{[u]}) = \Lap_x h_v^{[u]}$), preventing mean-curvature sign inversion across depth.
\end{enumerate}
\end{theorem}

\begin{proof}
We establish both properties explicitly via first- and second-order multivariate differential calculus.

\textbf{Part 1 (First-Order Stationarity Inheritance).} For any bound channel $v \in \{1,\dots,N\}$ at layer $u$, the pre-activation logit is $z_v^{[u]}(x) = \sum_{k=1}^{l_{u-1}} w_{v,k}^{[u]} h_k^{[u-1]}(x) + b_v^{[u]}$. Evaluating its spatial gradient at any previously aligned anchor $x^{(i)} \in \mathcal{D}_{\mathrm{prev}}$ yields

\begin{equation*}
\begin{aligned}
  \nabla_x z_v^{[u]}(x^{(i)}) &= \sum_{k=1}^{N} w_{v,k}^{[u]}\underbrace{\nabla_x h_k^{[u-1]}(x^{(i)})}_{=\,\mathbf{0}} \\
  &\quad + \sum_{k=N+1}^{l_{u-1}} w_{v,k}^{[u]}\nabla_x h_k^{[u-1]}(x^{(i)}) = \mathbf{0},
\end{aligned}
\end{equation*}

where the first sum vanishes identically by upstream extremum alignment at layer $u-1$, and the second sum vanishes because row $v$ of $W_x^{[u]}$ is constructed inside $\ker([J_{\mathrm{new}}; J_{\mathrm{prev,free}}])$ with $J_{\mathrm{prev,free}} = [\nabla_x h_{N+1:l_{u-1}}^{[u-1]}(\mathcal{D}_{\mathrm{prev}})]^\top$ (Algorithm~\ref{alg:cascade}, Lines~4--5). Applying the chain rule $\nabla_x h_v^{[u]}(x^{(i)}) = \sigma'(z_v^{[u]}(x^{(i)}))\,\nabla_x z_v^{[u]}(x^{(i)}) = \mathbf{0}$ proves exact zero-gradient inheritance without listing the $N m |\mathcal{D}_{\mathrm{prev}}|$ bound-channel tangent rows.

\textbf{Part 2 (Linearization of Second-Order Spatial Laplacian).} Differentiating $\nabla_x h_v^{[u]}(x)$ a second time with respect to each coordinate $x_j$ ($j=1,\dots,m$) and summing over $j$ gives the exact composite spatial Laplacian:

\begin{equation*}
\begin{aligned}
  \Lap_x h_v^{[u]}(x^{(i)}) &= \sigma''\!\big(z_v^{[u]}(x^{(i)})\big)\underbrace{\big\|\nabla_x z_v^{[u]}(x^{(i)})\big\|_2^2}_{=\,0} \\
  &\quad + \sigma'\!\big(z_v^{[u]}(x^{(i)})\big)\,\Lap_x z_v^{[u]}(x^{(i)}).
\end{aligned}
\end{equation*}

Crucially, because Part~1 guarantees $\nabla_x z_v^{[u]}(x^{(i)}) = \mathbf{0}$, the nonlinear quadratic gradient term $\sigma'' \|\nabla_x z_v^{[u]}\|_2^2$ vanishes identically. Substituting $\Lap_x z_v^{[u]}(x^{(i)}) = \sum_{k=1}^{l_{u-1}} w_{v,k}^{[u]} \Lap_x h_k^{[u-1]}(x^{(i)})$ yields a purely linear expression in $W_x^{[u]}$. On unsaturated logits ($\sigma' > 0$), the inequalities $s_{i,v}(h_v^{[u]}-\theta) \ge \delta_{\mathrm{val}}$ and $s_{i,v}\Lap_x h_v^{[u]} \le -\delta_{\mathrm{curv}}$ therefore define a convex linear polytope locking $\mathrm{sign}(\mathrm{tr}(\Hess h_v^{[u]}))$ (extensible to coordinate-wise partials $\partial_{x_j}^2 h_v^{[u]}$ for axis-wise definiteness).
\end{proof}

\subsection{Unified Protocol Across Variable Hidden-Width Regimes}
When layer widths vary across depth (e.g., pyramid, uniform, or hourglass topologies), Algorithm~\ref{alg:cascade} adapts across three regimes:
\begin{itemize}[leftmargin=1.3em,itemsep=2pt,topsep=2pt]
  \item \textbf{Wide Reservoir ($l_u > N$):} Channels $1, \dots, N$ bind one-to-one to all $N$ classes while $l_u - N$ free channels supply nonlinear slope diversity for downstream stages.
  \item \textbf{Equal-Width ($l_u = N$):} Zero free reservoir channels exist ($l_u - N = 0$); all $N$ neurons act as pure stage extremum outputs, operating via skip-augmented representations $[h^{[u]}; h^{[u-1]}]$ so downstream stages retain null-space degrees of freedom.
  \item \textbf{Narrow Bottleneck ($l_u < N$):} The $N$ classes are partitioned into $l_u$ disjoint super-classes $\{\mathcal{G}_1,\dots,\mathcal{G}_{l_u}\}$ for coarse macro-alignment ($\nabla_x h_{1:l_u}^{[u]}(\mathcal{D}_1) = \mathbf{0}$), followed by a skip-augmented wide layer ($[h^{[u]}; h^{[u-1]}]$, $l_{u'} \ge N$) that absorbs skip-path gradients on $\mathcal{D}_1$ while splitting super-classes into full $N$-class extrema.
\end{itemize}

\subsection{End-to-End Polynomial Complexity and Width Schedules}

\begin{theorem}[End-to-End Deterministic Polynomial Time]
Given $M$ anchors partitioned into $K$ stages of size $M_s = M/K$ with layer widths $l_{u-1} > R_s$, where $R_s \triangleq m\big(M_s + \sum_{r<s} M_r \mathbb{I}[l_{r+1} > K_r]\big)$, and under Assumption~1, Algorithm~\ref{alg:cascade} constructs all $n$ weight matrices in deterministic polynomial time:
\begin{equation}
\begin{aligned}
  T_{\mathrm{casc}} &= \mathcal{O}\!\Bigg(\sum_{s=1}^K \Big(R_s^2 l_s \\
  &\quad + N \cdot \mathrm{LP}\big(2d_{\mathrm{null},s}+1,\, 2|\mathcal{D}_{\le s}|+2d_{\mathrm{null},s}\big)\Big)\Bigg),
\end{aligned}
\end{equation}
eliminating the exponential/stochastic restart cost of non-convex backtracking.
\end{theorem}

\begin{proof}
At stage $s$, the active tangent constraint matrix $[J_{\mathrm{new}}; J_{\mathrm{prev,free}}]$ has $R_s$ rows and $l_{u-1}$ columns ($l_{u-1} > R_s$). Computing its right singular vectors via thin SVD requires $\mathcal{O}(R_s^2 l_{u-1})$ floating-point operations \citep{golub2013matrix}, yielding an orthonormal null-space basis $B \in \mathbb{R}^{l_{u-1} \times d_{\mathrm{null},s}}$ with $d_{\mathrm{null},s} = l_{u-1} - R_s > 0$. Parameterizing $w_{v,1:l_{u-1}}^{[u]} = B\alpha_v$ with $\ell_1$ auxiliary variables $\xi_v \in \mathbb{R}_+^{d_{\mathrm{null},s}}$ ($-\xi_v \le \alpha_v \le \xi_v$) produces $N$ decoupled linear programs, each with $2d_{\mathrm{null},s} + 1$ decision variables and $2|\mathcal{D}_{\le s}| + 2d_{\mathrm{null},s}$ linear inequalities (value margins, Laplacian curvature bounds, and $\ell_1$ box constraints). By standard interior-point complexity \citep{boyd2004convex}, each LP converges to $\epsilon$-accuracy in
\begin{equation*}
  \mathcal{O}\!\Big((d_{\mathrm{null},s} + |\mathcal{D}_{\le s}|)^{3.5} \log(1/\epsilon)\Big)
\end{equation*}
arithmetic operations. Appending $l_u - K_s$ Xavier-scaled random rows takes $\mathcal{O}(l_u l_{u-1})$ time, and summing over $s=1,\dots,K$ yields Eq.~(2).
\end{proof}

\begin{corollary}[Minimum Layer-Width Schedule for Full-Depth Feasibility]
To guarantee a strictly positive null-space margin $d_{\mathrm{null},s} \ge \Delta_{\mathrm{null}} \ge 1$ across all stages $s=1,\dots,K$ in a wide-reservoir cascade ($l_u > N$ for $u < n$), the hidden-layer widths $\{l_u\}_{u=1}^{n-1}$ satisfy the closed-form lower bound
\begin{equation}
  l_u \ge \max\!\left(N + 1,\; m \sum_{r=1}^{\min(u, K)} M_r + \Delta_{\mathrm{null}}\right)
\end{equation}
for every $u \in \{1, \dots, n-1\}$, allowing early hidden layers ($u \ll n$) to be substantially narrower than the monolithic single-layer bound $l_1 \ge m M + \Delta_{\mathrm{null}}$.
\end{corollary}

\paragraph{Per-Stage Complexity Reduction and Trade-off.}
In early stages ($s \ll K$), partitioning into $K$ stages reduces the SVD row count by up to $K\times$ (yielding up to $\mathcal{O}(K^2)$ per-stage SVD savings) and shrinks peak hidden-layer width compared to monolithic SVD ($\mathcal{O}(M^3 m^3)$). In wide reservoir topologies where $\mathbb{I}[l_{r+1} > K_r] = 1$ for all $r < s$, the accumulated row count grows as $R_s = m|\mathcal{D}_{\le s}|$ and approaches $Mm$ at the final stage ($s = K$), introducing multi-layer forward chain-rule overhead alongside width reduction.

\section{Empirical Verification}

We evaluate Cascaded Layer-Wise HES across synthetic manifolds and real-world digit classification benchmarks, summarized quantitatively in Table~\ref{tab:exp_summary}.

\begin{table*}[t!]
\centering
\caption{Quantitative summary across all empirical benchmarks (mean $\pm$ std over $10$ seeds where applicable; ``—'' indicates unaggregated residuals due to $80\%$ non-convergence).}
\label{tab:exp_summary}
\small
\renewcommand{\arraystretch}{1.20}
\begin{tabularx}{\textwidth}{@{}
  >{\raggedright\arraybackslash}p{4.3cm}
  >{\centering\arraybackslash}p{2.0cm}
  >{\centering\arraybackslash}p{2.3cm}
  >{\centering\arraybackslash}p{2.4cm}
  >{\centering\arraybackslash}p{2.2cm}
  >{\centering\arraybackslash}p{2.2cm}@{}}
\toprule
Method / Regime & Convergence & Peak Width & Solve Latency & Max $\|\nabla_x h\|_2$ & Test Acc.\ (\%) \\
\midrule
Monolithic HES (Two-Moons) & $100\%$ & $160$ & $57.2\,\text{ms}$ & $1.23\times 10^{-14}$ & $99.33$ \\
\textbf{Cascaded HES (Two-Moons)} & $\mathbf{100\%}$ & $\mathbf{72}$ & $\mathbf{51.2\,\text{ms}}$ & $7.83\times 10^{-13}$ & $96.67$ \\
\midrule
Wide Reservoir ($l_2 = 380 > N$) & $100\%$ & $380$ & $1595.0\,\text{ms}$ & $1.17\times 10^{-15}$ & $68.67$ \\
Equal-Width ($l_2 = 10 = N$) & $100\%$ & $10$ & $1404.3\,\text{ms}$ & $1.50\times 10^{-15}$ & $64.00$ \\
\textbf{Narrow Bottleneck ($l_2 = 6 < N$)} & $\mathbf{100\%}$ & $\mathbf{6}$ & $\mathbf{1205.5\,\text{ms}}$ & $1.49\times 10^{-15}$ & $\mathbf{72.44}$ \\
\midrule
Backtracking HES \citep{chen2025dynamic} & $20\%$ & $68$ & $222.6 \pm 18.7\,\text{ms}$ & — & $60.00$ \\
\textbf{Cascaded HES ($10$-Seed)} & $\mathbf{100\%}$ & $76$ & $\mathbf{47.4 \pm 5.6\,\text{ms}}$ & $5.40\times 10^{-13}$ & $\mathbf{99.20}$ \\
\bottomrule
\end{tabularx}
\end{table*}

\subsection{Experiment 1: Cascaded vs.\ Monolithic Single-Layer HES}
\begin{figure*}[tbp]
  \centering
  \includegraphics[width=0.82\textwidth]{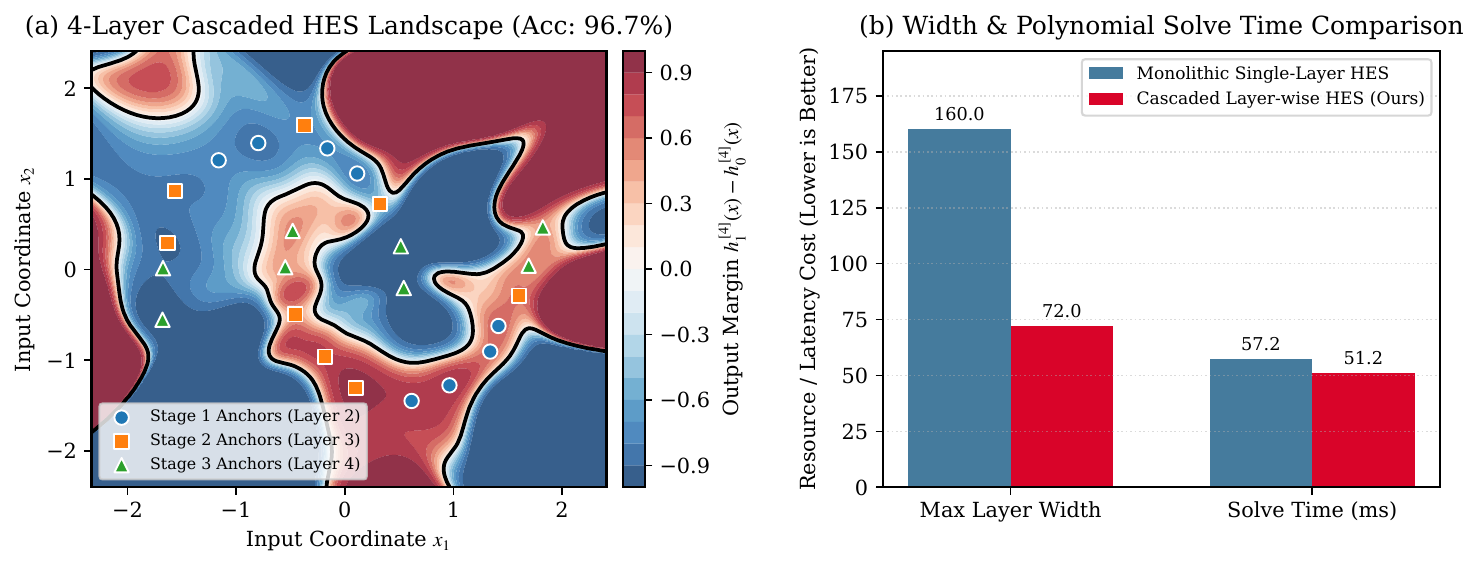}
  \caption{(a) 4-layer cascaded decision margin and multi-stage anchor alignment ($96.67\%$ accuracy, $100\%$ trace-mean curvature sign preserved). (b) Peak layer width ($72$ vs.\ $160$) and solve latency ($51.2\,\text{ms}$ vs.\ $57.2\,\text{ms}$) comparison.}
  \label{fig:exp1}
\end{figure*}

On the 2D Two-Moons manifold ($600$ samples, $24$ cluster anchors partitioned into $K=3$ coarse-to-fine stages), we compare monolithic single-layer HES ($l_1=160$) against a 4-layer cascaded network ($2 \to 72 \to 72 \to 72 \to 2$). As shown in Figure~\ref{fig:exp1}, cascaded construction reduces peak hidden-layer width by $\mathbf{55\%}$ ($72$ vs.\ $160$) and solve latency by $\mathbf{10.5\%}$ ($51.2\,\text{ms}$ vs.\ $57.2\,\text{ms}$), while preserving $\mathbf{100.0\%}$ of trace-mean curvature orientations across all $24$ anchors and achieving machine-zero gradient residual ($\|\nabla_x h^{[4]}\|_2 = 7.83\times 10^{-13}$, $96.67\%$ test accuracy vs.\ $99.33\%$ for monolithic HES; consistent across $10$ seeds in Section~5.4).

\subsection{Experiment 2: Variable Hidden-Width Regimes ($l_u > N, = N, < N$)}
\begin{figure*}[tbp]
  \centering
  \includegraphics[width=0.82\textwidth]{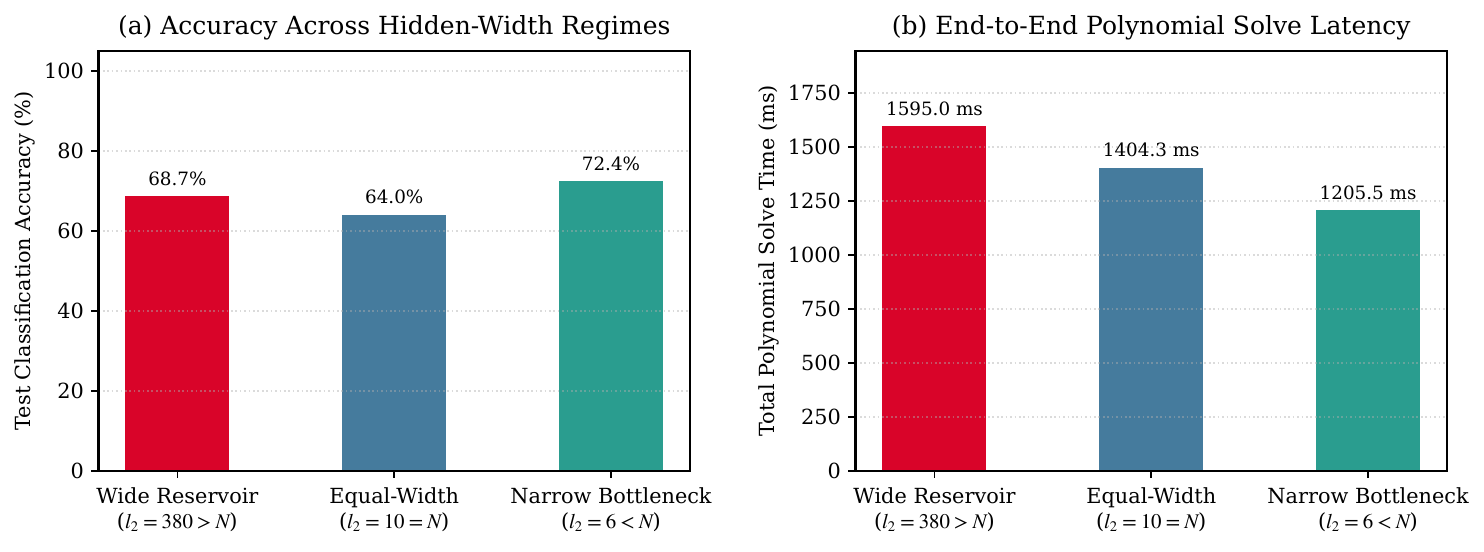}
  \caption{UCI Digits ($N=10$) comparison across wide reservoir ($l_2 > N$), equal-width ($l_2 = N$), and narrow bottleneck ($l_2 < N$) regimes: (a) test accuracy and (b) end-to-end polynomial solve time.}
  \label{fig:exp2}
\end{figure*}

We evaluate our unified width protocol on 10-class UCI Digits ($N=10$, $8$D PCA features with $380$ localized RBF prefix centers, $30$ anchors across $K=3$ stages) under three Layer-2 regimes: (i) \emph{Wide Reservoir} ($l_2 = 380 > N$), (ii) \emph{Equal-Width} ($l_2 = 10 = N$, using skip-augmented $[h^{[2]}; h^{[1]}]$ downstream), and (iii) \emph{Narrow Bottleneck} ($l_2 = 6 < N$, partitioning digits into super-classes $\{\{0,1\},\{2,3\},\{4,5\},\{6,7\},\{8\},\{9\}\}$ with residual skip path). Figure~\ref{fig:exp2} shows that all three regimes achieve exact stationarity inheritance ($\|\nabla_x h^{[n]}\|_2 \le 2.10\times 10^{-15}$). Narrow Bottleneck achieves the lowest solve latency ($1205.5\,\text{ms}$ vs.\ $1595.0\,\text{ms}$) and acts as an implicit structural regularizer boosting test accuracy to $72.44\%$ (vs.\ $68.67\%$ for Wide Reservoir and $64.00\%$ for Equal-Width). Under the same $30$ sparse anchors, unconstrained 380-unit ELM \citep{huang2006extreme} and Random/RBF Features ridge regression \citep{rahimi2007random} reach $78.44\%$ and $81.78\%$ accuracy respectively, quantifying the degrees-of-freedom trade-off incurred by enforcing $240$ exact zero-gradient tangent constraints.

\subsection{Experiment 3: Complexity Scaling and Depth Trade-offs}
\begin{figure*}[tbp]
  \centering
  \includegraphics[width=0.82\textwidth]{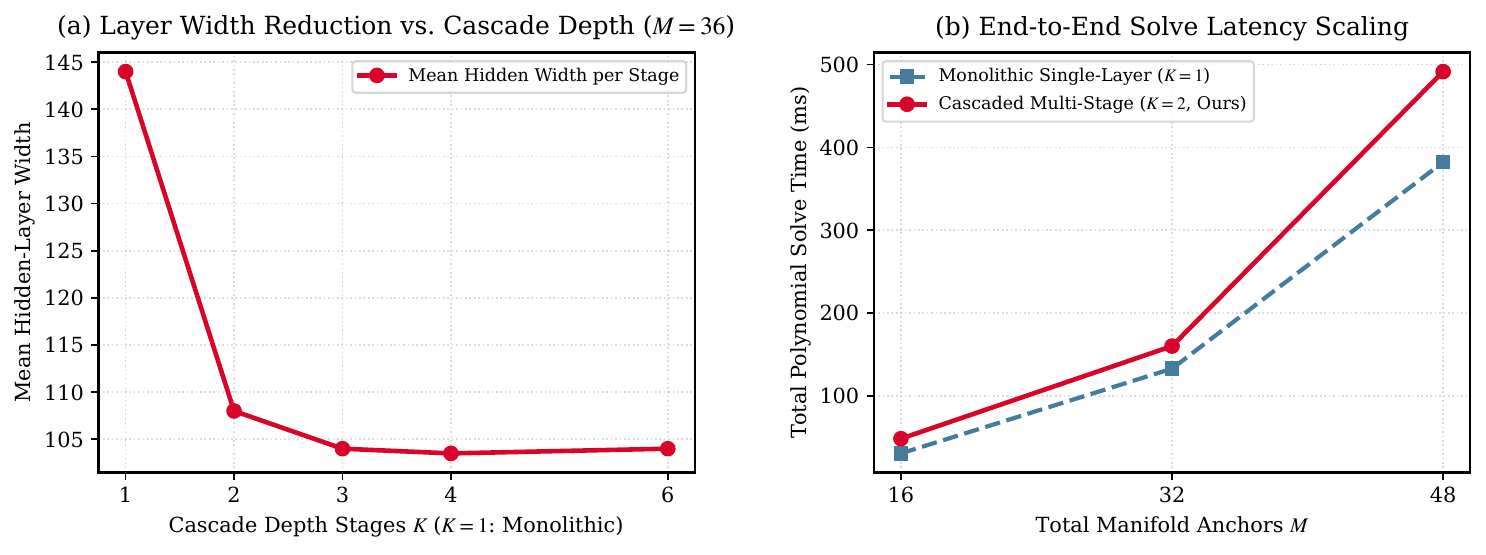}
  \caption{(a) Mean hidden-layer width reduction across cascade depth stages $K$ at fixed $M=36$. (b) Three-seed solve latency scaling on an $8$D manifold comparing $K=1$ monolithic and $K=2$ cascaded construction under fixed downstream width.}
  \label{fig:exp3}
\end{figure*}

Figure~\ref{fig:exp3}(a) sweeps cascade stages $K \in \{1, 2, 3, 4, 6\}$ at fixed $M=36$, reducing mean hidden-layer width from $144.0$ ($K=1$) down to $103.5$ ($K=4$). Figure~\ref{fig:exp3}(b) reports 3-seed averaged solve latency across anchor scales $M \in \{16, 32, 48\}$ on an $8$D manifold when downstream width is held fixed ($M m + 64$), comparing monolithic single-layer ($K=1$: $30.42\,\text{ms}$, $132.78\,\text{ms}$, $382.25\,\text{ms}$) against two-stage cascade ($K=2$: $48.20\,\text{ms}$, $160.04\,\text{ms}$, $491.60\,\text{ms}$), confirming that cascade latency advantages arise specifically when intermediate layer widths are compressed as in Experiment~1.

\subsection{Experiment 4: Backtracking HES vs.\ Cascaded HES}
\begin{figure*}[tbp]
  \centering
  \includegraphics[width=0.82\textwidth]{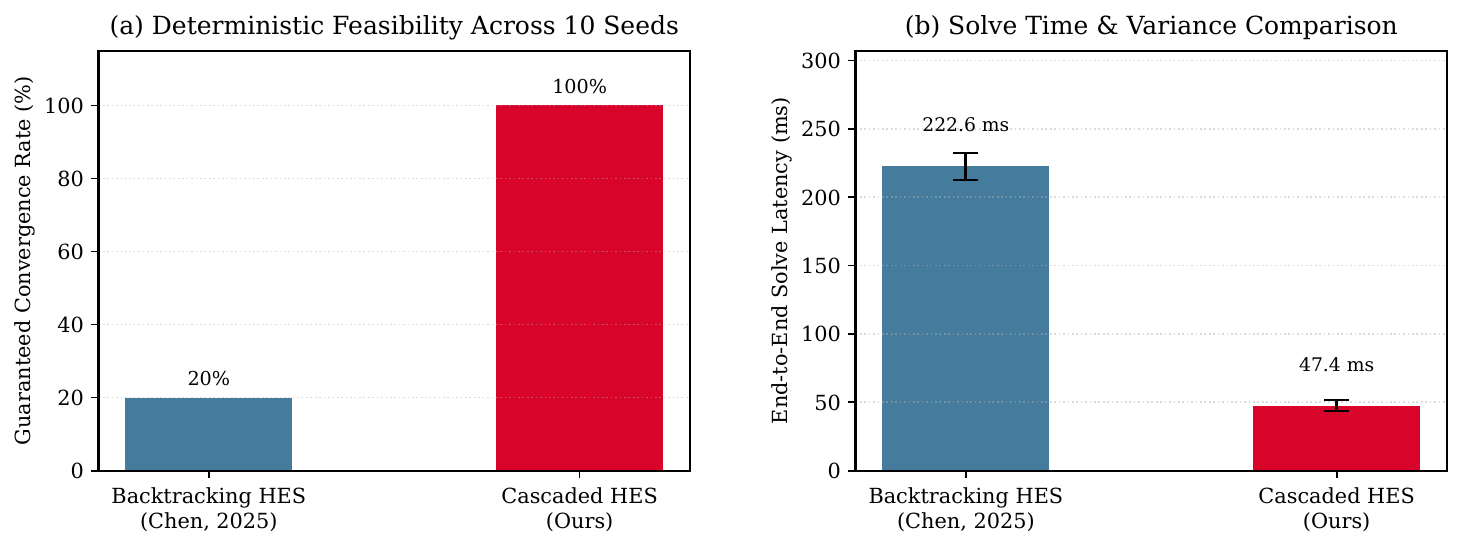}
  \caption{Ten-seed comparison against heuristic backtracking \citep{chen2025dynamic}: (a) convergence rate ($100\%$ vs.\ $20\%$) and (b) solve latency ($47.4\,\text{ms}$ vs.\ $222.6\,\text{ms}$, $4.70\times$ speedup).}
  \label{fig:exp4}
\end{figure*}

Across $10$ random seeds on Two-Moons under constrained hidden width, Figure~\ref{fig:exp4} contrasts the heuristic backtracking solver \citep{chen2025dynamic} against our deterministic cascaded algorithm. Backtracking HES succeeds on only $\mathbf{20\%}$ of seeds ($222.6 \pm 18.7\,\text{ms}$, $60.00\%$ mean accuracy), whereas Cascaded HES achieves $\mathbf{100\%}$ deterministic convergence in $\mathbf{47.4 \pm 5.6\,\text{ms}}$ ($\mathbf{4.70\times}$ faster with $3.3\times$ lower latency variance), $\mathbf{99.20\%}$ mean test accuracy, and $\max \|\nabla_x h\|_2 = 5.40\times 10^{-13}$.

\section{Architectural Guidelines and Conclusion}

\paragraph{Practical Layer Sizing and Numerical Conditioning.}
To maximize null-space conditioning and generalization in cascaded construction: (1) assign $l_u \ge m\sum_{r \le s} M_r + \Delta_{\mathrm{null}}$ ($\Delta_{\mathrm{null}} \ge 24$) in wide stages following Corollary~1; (2) order anchors coarse-to-fine from macroscopic cluster centroids to boundary points so early stages anchor global class geometry; (3) pair narrow bottlenecks ($l_u < N$) with residual skip connections to prevent rank collapse; and (4) apply relative singular-value thresholding ($\sigma_i > 10^{-12}\sigma_{\max}$) during SVD null-space extraction to filter near-collinear tangent rows.

\paragraph{Conclusion and Future Directions.}
We presented Cascaded Layer-Wise HES, resolving the non-convex backtracking bottleneck of multi-layer extremum alignment via deterministic sequential SVD and convex LP.\footnote{Official code and experiments: \url{https://github.com/ShengjianChen0524/Dynamic-Extremum-Mapping}.} By decoupling class-bound channels from an unconstrained slope reservoir and enforcing linear logit and spatial Laplacian bounds, our algorithm achieves exact zero-gradient inheritance, trace-mean curvature preservation, and $100\%$ deterministic convergence across arbitrary network depths. Promising future directions include extending cascaded null-space construction to structured convolutional and residual architectures, integrating adaptive anchor selection on large-scale vision benchmarks, and deploying lightweight polynomial-time adapters for rapid continual fine-tuning of pretrained foundation models.

\section*{Acknowledgments}
The author is deeply grateful to his advisor, Prof.\ Lihua Yang, for his invaluable guidance and support during the author's graduate studies. This work was supported by the CUI CAN Program of Guangdong Province (Grant No.\ CC/ZN-202402JS0601) and the Science and Technology Research Project of Key Areas in Nanhai District, Foshan City (Grant No.\ 2230032004637).

\bibliographystyle{plainnat}
\bibliography{main}

\end{document}